%% file: technical_report.tex
\documentclass[10pt,a4paper]{article}
\input{technical_report_style}

\begin{document}
\thispagestyle{cover}
\ReportAccentBar
\pdfbookmark[0]{Object Anchor}{cover}
\begingroup
\setlength{\parskip}{3pt}
\vspace*{-29pt}
\noindent\raisebox{-.5\height}{\GenuxLogo}\hfill
  \raisebox{\dimexpr-.5\height-7pt\relax}[0pt][0pt]{%
    \sffamily\small\bfseries\textcolor{ReportAccent}{TECHNICAL REPORT}}\par
\ReportRuleLine
\vspace{8pt}
{\centering
  {\sffamily\bfseries\fontsize{12.5}{16}\selectfont\color{ReportInk}
    Object Anchor: Scaling Instance-Centric Generative Video Rendering\par}
  \vspace{7pt}
  {\normalsize\color{ReportInk}
    Liujia Ma\textsuperscript{1,2,*},
    Yiming Hao\textsuperscript{1,*\textdaggerdbl},
    Jiewen Xiao\textsuperscript{1},
    Yuantao Chen\textsuperscript{1,2},
    Mutian Xu\textsuperscript{2},
    Xiaoguang Han\textsuperscript{1,2,3,\textdagger}\par}
  \vspace{2pt}
  {\small\color{ReportInk}
    \textsuperscript{1}SSE, CUHKSZ\quad
    \textsuperscript{2}GenuX\quad
    \textsuperscript{3}FNii-Shenzhen\par}
  \vspace{1pt}
  {\small\color{ReportGray}
    \textsuperscript{*}Equal contribution\qquad
    \textsuperscript{\textdaggerdbl}Project Lead\qquad
    \textsuperscript{\textdagger}Corresponding author\par}
}
\vspace{4pt}
\ReportRuleLine
\vspace{6pt}
\noindent\makebox[\linewidth][c]{%
  \begin{minipage}{1.12\linewidth}
    \centering
    \includegraphics[width=\linewidth,trim=20bp 94bp 20bp 100bp,clip]{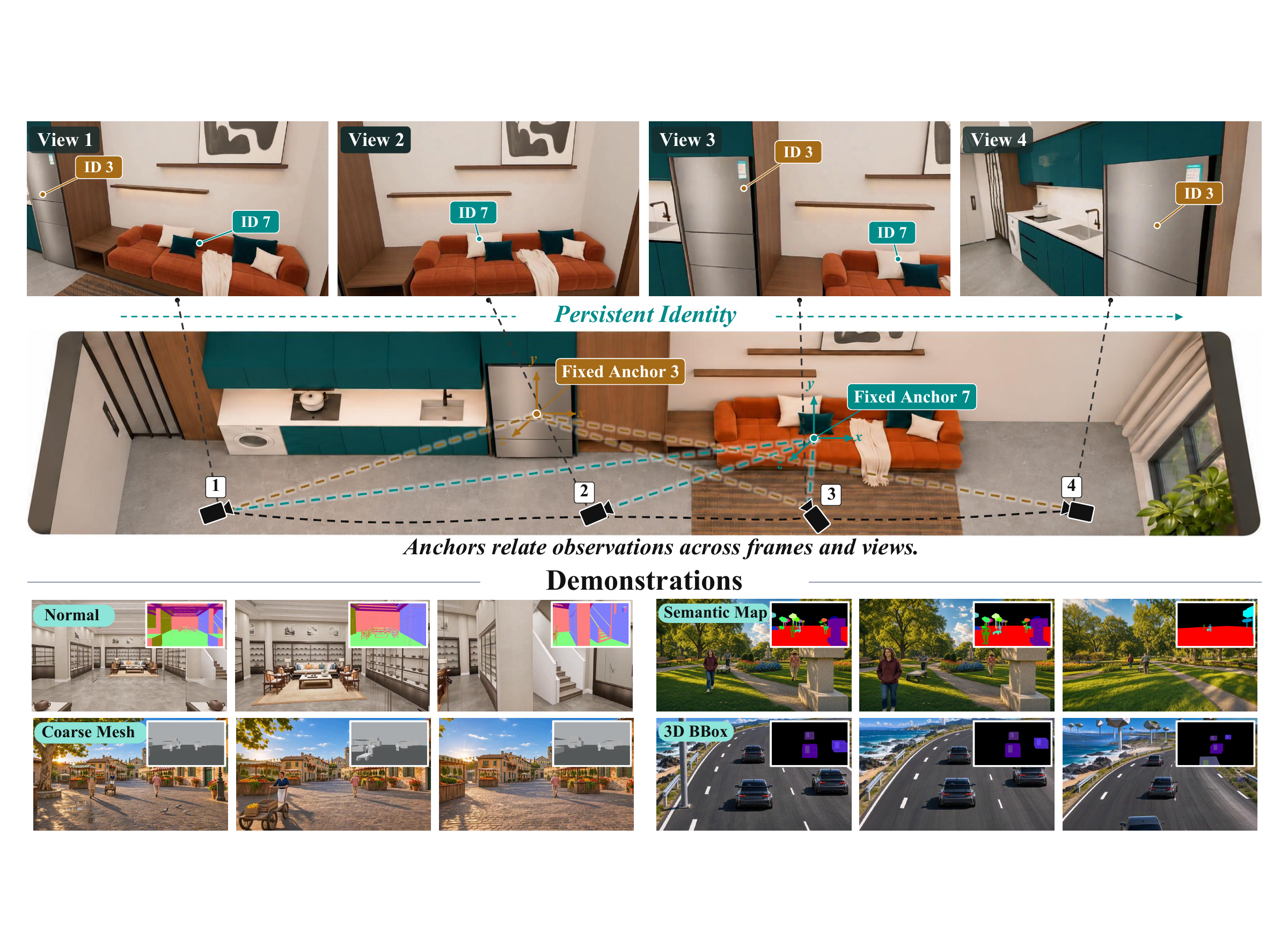}
    \captionof{figure}{\textbf{Object Anchor.} Persistent instance IDs and fixed anchors relate observations across views and time.}
    \label{fig:teaser}
  \end{minipage}}

\vspace{8pt}
\noindent
\begin{tikzpicture}
\node[draw=ReportRule,fill=ReportTint,rounded corners=5pt,line width=.8pt,
  inner xsep=10pt,inner ysep=8pt,text width=\dimexpr\linewidth-21pt,align=justify] {%
  {\sffamily\large\bfseries\color{ReportInk}Abstract}\par\smallskip
  \small\input{sec/report/0_abstract}
  \par\smallskip
  \textbf{Project page:} \url{https://genuxtech.com/research/object-anchor/}
};
\end{tikzpicture}
\par\endgroup

\clearpage
\pdfbookmark[0]{Contents}{contents}
{\small\tableofcontents}
\clearpage

\input{sec/report/1_intro}
\input{sec/2_related_work}
\input{sec/report/3_dataset}
\input{sec/report/3_method}
\input{sec/report/4_experiments}
\input{sec/report/5_ablation}
\FloatBarrier
\input{sec/6_conclusion}

\input{sec/report/7_more_results}

\FloatBarrier
\Needspace{6\baselineskip}
\phantomsection\addcontentsline{toc}{section}{References}
{\small
\setlength{\bibsep}{4pt plus 1pt}
\bibliographystyle{ieeenat_fullname}
\bibliography{references}
}
\end{document}

%% file: technical_report_style.tex
\usepackage{fontspec}
\usepackage[a4paper,left=25mm,right=25mm,top=25mm,bottom=24mm,headheight=14pt,headsep=17pt,footskip=30pt]{geometry}
\usepackage[dvipsnames]{xcolor}
\usepackage{graphicx}
\usepackage{amsmath,booktabs,colortbl,array,tabularx,multirow}
\usepackage{unicode-math}
\AtBeginDocument{\let\setminus\smallsetminus}
\newcommand{\ReportDisplaySpacing}{%
  \setlength{\abovedisplayskip}{4pt plus 1pt minus 1pt}%
  \setlength{\belowdisplayskip}{4pt plus 1pt minus 1pt}%
  \setlength{\abovedisplayshortskip}{0pt plus 1pt}%
  \setlength{\belowdisplayshortskip}{3pt plus 1pt minus 1pt}}
\AddToHook{cmd/normalsize/after}{\ReportDisplaySpacing}
\AtBeginDocument{\ReportDisplaySpacing}
\usepackage{placeins,etoolbox,xspace}
\usepackage{caption,subcaption,wrapfig}
\usepackage{enumitem}
\usepackage{tocloft,fancyhdr,eso-pic,tikz,needspace}
\usepackage[hyphens]{url}
\usepackage[numbers,sort&compress]{natbib}
\usepackage[colorlinks,breaklinks,linktoc=all,bookmarksopen]{hyperref}
\usepackage[capitalize]{cleveref}

\definecolor{ReportInk}{HTML}{261B2C}
\definecolor{ReportGray}{HTML}{645468}
\definecolor{ReportAccent}{HTML}{533382}
\definecolor{ReportRule}{HTML}{CEAD89}
\definecolor{ReportTint}{HTML}{FBF5EE}
\definecolor{ReportGold}{HTML}{E5BD90}
\colorlet{cvprblue}{ReportAccent}
\hypersetup{linkcolor=ReportAccent,citecolor=ReportAccent,urlcolor=ReportAccent,
  pdftitle={Object Anchor: Scaling Instance-Centric Generative Video Rendering},
  pdfauthor={Liujia Ma, Yiming Hao, Jiewen Xiao, Yuantao Chen, Mutian Xu, Xiaoguang Han},
  pdfsubject={Technical report}}

\newcommand{\GenuxLogo}{%
  \begin{tikzpicture}[baseline=(current bounding box.south)]
    \clip[rounded corners=3pt] (0,0) rectangle (108pt,34pt);
    \node[inner sep=0pt,anchor=south west] at (0,0)
       {\includegraphics[pagebox=cropbox,width=108pt]{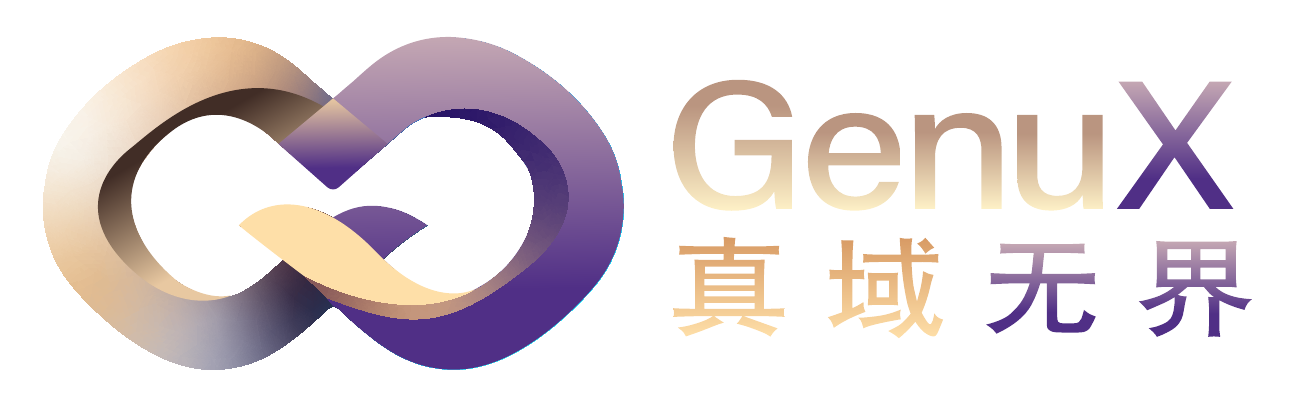}};
  \end{tikzpicture}}
\newcommand{\ReportAccentBar}{\AddToShipoutPictureBG*{%
  \AtPageUpperLeft{\raisebox{-4pt}{%
    \textcolor{ReportAccent}{\rule{.79\paperwidth}{4pt}}%
    \textcolor{ReportGold}{\rule{.21\paperwidth}{4pt}}}}}}
\newcommand{\ReportRuleLine}{\par\noindent{\color{ReportRule}\rule{\linewidth}{.8pt}}\par}

\makeatletter
\renewcommand{\@seccntformat}[1]{\textcolor{ReportAccent}{\csname the#1\endcsname}\hspace{.6em}}
\renewcommand{\section}{\Needspace{5\baselineskip}\@startsection{section}{1}{\z@}
  {-2.0ex \@plus -.4ex}{.9ex}{\sffamily\large\bfseries\color{ReportAccent}}}
\renewcommand{\subsection}{\Needspace{5\baselineskip}\@startsection{subsection}{2}{\z@}
  {-1.65ex \@plus -.4ex}{.65ex}{\sffamily\normalsize\bfseries\color{ReportAccent}}}
\renewcommand{\subsubsection}{\Needspace{5\baselineskip}\@startsection{subsubsection}{3}{\z@}
  {-1.2ex \@plus -.3ex}{.5ex}{\sffamily\normalsize\bfseries\color{ReportInk}}}
\makeatother

\newcommand{\ReportFooter}{\textcolor{ReportRule}{\rule{12pt}{1.2pt}}\enspace
  {\small\textcolor{ReportGray}{\thepage}}\enspace
  \textcolor{ReportRule}{\rule{12pt}{1.2pt}}}
\newcommand{\ReportRunningTitle}{Object Anchor: Scaling Instance-Centric Generative Video Rendering}
\fancypagestyle{plain}{%
  \fancyhf{}
  \fancyhead[C]{\small\textcolor{ReportInk}{\ReportRunningTitle}}
  \fancyfoot[C]{\ReportFooter}
  }
\fancypagestyle{cover}{%
  \fancyhf{}\fancyfoot[C]{\ReportFooter}
  }
\AtBeginEnvironment{table}{\renewcommand{\arraystretch}{1.14}}
\newcommand{\ReportTextPanel}[3]{%
  \par\noindent
  \begin{minipage}[t]{\dimexpr\linewidth-#1\linewidth-12pt\relax}
    \vspace{0pt}\raggedright\setlength{\parskip}{3pt}
    #2%
  \end{minipage}\hfill
  \begin{minipage}[t]{#1\linewidth}
    \vspace{0pt}%
    \captionsetup{hypcap=false}%
    #3%
  \end{minipage}%
  \par%
}
\setlist{itemsep=2pt,topsep=3pt}
\makeatletter
\DeclareRobustCommand\onedot{\futurelet\@let@token\@onedot}
\def\@onedot{\ifx\@let@token.\else.\null\fi\xspace}
\makeatother

\crefname{section}{Sec.}{Secs.}
\crefname{figure}{Fig.}{Figs.}
\crefname{table}{Table}{Tables.}

%% file: sec/report/0_abstract.tex
Generative rendering transforms coarse 3D renderings into photorealistic videos, combining the precise spatial and motion control of 3D graphics with the realism of video generation model.
However, geometric conditioning controls where objects appear but does not explicitly establish correspondence across views and time, leading to inconsistent object appearances under motion and scene revisits. We argue that each object should have a persistent spatial anchor, providing a shared reference for relating its observations.
Based on this insight, we introduce Object Anchor, an instance-centric framework for generative rendering. At its core, InstRoPE extends conventional rotary position embeddings with instance identity and the 6-DoF camera-to-anchor transform. By defining a fixed anchor for each object in world coordinates, InstRoPE enables attention to reason about observations in consistent object-centric reference coordinates.
To support training and evaluation for generative rendering, we construct HyperScene, a dataset of real artist-modeled indoor scenes with complete instance-level meshes and annotations. It includes short (5--15 s) and long (1--2 min) rendered videos featuring static and dynamic objects, with physically simulated object motion.
We verify our design on MiniMax-H3 and Wan2.1-I2V-14B. Object Anchor achieves state-of-the-art object consistency and camera following among open-source models on PROWBench.

%% file: sec/report/1_intro.tex
\section{Introduction}
\label{sec:introduction}

Recent coding models, such as Claude Fable 5.1~\cite{anthropic2026fable51} and GPT-6 Astra~\cite{openai2026gpt6astra}, motivate the use of programs to specify scene geometry and object state.
Video generation models then serve as renderers, synthesizing detailed visual observations~\cite{chi2026agentgarten,wang2026videocoder}.
Such combination is driving advances in world simulation~\cite{huang2026programmableworld}, robot learning~\cite{huang2026roborender}, and interactive content creation~\cite{zhang2026matrixgame4,cao20264director}.
However, existing generative video renderers face a key limitation in instance consistency, particularly for scene revisiting and dynamic objects~\cite{alayalab2026prowbench}.
\begin{figure}[htbp]
    \centering
    \includegraphics[width=\linewidth]{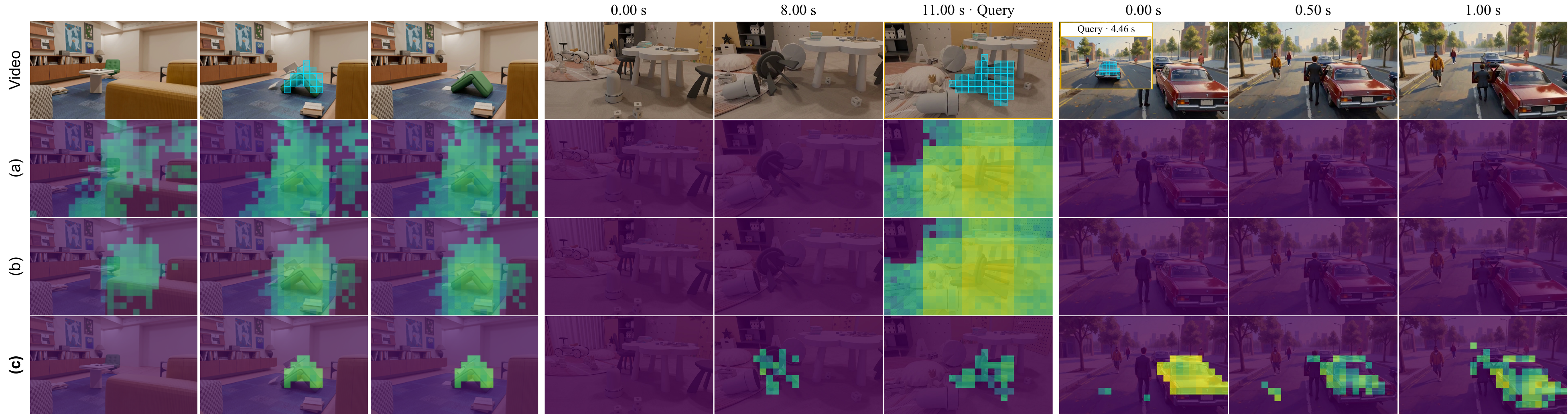}
    \caption{\textbf{Attention visualization across three cases.} Rows show the video, (a) the backbone with standard RoPE, (b) the backbone branch with LoRA, and \textbf{(c) the InstRoPE branch.} Cyan marks the query tokens. In the left case, the query is the fallen chair in the middle frame. InstRoPE remains focused on the chair in subsequent frames and does not attend to the earlier upright chair seen from a different viewpoint, whereas standard RoPE spreads attention across irrelevant regions. The middle and right panels show two additional cases.}
    \label{fig:attention_visualization}
\end{figure}

Existing approaches have explored memory mechanisms or various 3D conditions to improve consistency.
Memory-based methods use historical observations to support scene revisiting~\cite{xu2026ucm,yu2026memlearner}, but their limited frame-level context provides only partial, view-dependent observations of few objects.
3D-based methods render point clouds~\cite{zhang2026worldstereo}, 3D Gaussians~\cite{zheng2026versecrafter}, and coarse 3D mesh~\cite{gomez2026c2r} into view-aligned conditioning signals for video generation.
However, 3D conditions primarily constrain where objects appear, but do not explicitly establish object-level correspondence across views and time.
Intuitively, we attribute such consistency limitations to a lack of explicit object-level awareness in conventional positional encoding.
Specifically, RoPE~\cite{su2021roformer} encodes the correspondence between tokens using their temporal and spatial grid indices.
Yet, camera and object motion can change how an object's 3D surface projects onto this grid, with occlusion or periods outside the field of view further interrupting such correspondence.

This lack of explicit object-level relationship drives \textit{our core design principle: each object should have a persistent anchor that provides a shared reference for relating its observations across views and time.}
Following this principle, we design InstRoPE around object anchors defined in world coordinates. Each anchor is a 3D coordinate system initialized from the object's centroid and bbox orientation and held fixed throughout the video. Each token uses its corresponding object's identity and the 6-DoF camera-to-anchor transform for positional encoding.
Observations associated with the same object thus share a spatial reference across frames, as shown in Fig.~\ref{fig:attention_visualization}. The anchor remains fixed when the object translates or rotates, while rendered conditions specify its current geometry and motion.

Meanwhile, existing indoor scene datasets with complete instance meshes and annotations~\cite{fu2021front,khanna2024hssd,zhong2025internscenes,kim2026molmospaces} remain limited in diversity and instance coverage.
These limitations pose a data bottleneck for training video generation models to learn reliable object-level correspondence.
We therefore construct \textbf{HyperScene}, comprising 22{,}126 real artist-modeled indoor scenes and 3.8 million object instances with complete meshes and annotations.
We use heuristic rules to synthesize camera trajectories and physics simulation~\cite{greff2022kubric} to synthesize object motion, rendering 40{,}000 walkthrough clips of static scenes (5\,s), 40{,}000 clips with multiple dynamic objects (15\,s), and 7{,}000 long fly-through videos of static scenes (1--2\,min).

Built on MiniMax-H3~\cite{minimax2026h3} and Wan2.1-I2V-14B~\cite{wan2025wan}, \textbf{Object Anchor} achieves state-of-the-art object consistency, camera following, and memory among open-source models.
Our main contributions are:
\begin{itemize}
    \item We introduce \textbf{InstRoPE:} a new positional encoding technique, which injects both instance identity and 6-DoF camera-to-anchor transform into a transformer's self-attention blocks and establishes object-level correspondence for enhancing object consistency in video generation.

    \item We construct \textbf{HyperScene:} a dataset of real artist-modeled indoor scenes with complete instance-level meshes and annotations, providing a foundation for future research on world modeling and generative video rendering.

    \item We present \textbf{Object Anchor:} an instance-centric generative renderer, achieving state-of-the-art performance among open-source models on PROWBench.

\end{itemize}

%% file: sec/2_related_work.tex
\section{Related Work}
\label{sec:related_work}

\subsection{Instance-Centric Scene Datasets}
Indoor scene datasets derive geometric and semantic supervision from captured reconstructions~\cite{dai2017scannet,chang2017matterport3d,straub2019replica,yeshwanth2023scannetpp}, professionally designed synthetic scenes~\cite{zheng2020structured3d,roberts2021hypersim,fu2021front,khanna2024hssd}, and procedural generation~\cite{deitke2022procthor,raistrick2024infinigenindoors}.
Scene datasets also incorporate physical relations~\cite{kim2026tetris3d} and language grounding~\cite{yang2025grand}.
For dynamic scenes, Kubric~\cite{greff2022kubric} generates instance-level 3D annotations, while Aria Digital Twin~\cite{pan2023ariadigitaltwin} pairs real recordings with object meshes and tracked poses.
Recent work scales scene datasets through synthesis.
InternScenes~\cite{zhong2025internscenes} combines real-to-sim retrieval, procedural generation, and designer-created layouts into approximately 40K scenes with 1.96M object instances.
MolmoSpaces~\cite{kim2026molmospaces} combines procedural layouts from ProcTHOR~\cite{deitke2022procthor} with language-guided generation from Holodeck~\cite{yang2024holodeck}, providing over 230K environments and a library of 130K object models.
However, reliance on source assets and generation priors can restrict diversity and propagate model biases~\cite{yang2024holodeck}.
HyperScene comprises 22{,}126 scenes modeled by artists and 3.8 million object instances with complete meshes and persistent identities, paired with static and dynamic videos for generative rendering.

\subsection{Generative Video Rendering}
Early video-to-video synthesis~\cite{wang2018vid2vid} established a control-to-video formulation, later adopted for translating 3D control videos into target videos~\cite{nvidia2025cosmostransfer1,liang2025diffusionrenderer,huang2026alayarenderer,huang2026roborender,nvidia2026dlss5}.
Such conditioning incorporates 3D layouts and bboxes~\cite{wang2024drivedreamer,gao2025magicdrivev2}, voxel or mesh scenes~\cite{lu2025infinicube,gomez2026c2r,cao20264director}, or point-cloud and Gaussian representations~\cite{cao2025uni3c,yu2025trajectorycrafter,zheng2026versecrafter}.

As video foundation models advance~\cite{minimax2026h3,nvidia2026cosmos3}, camera-conditioned world models increasingly synthesize videos from an initial image and text along prescribed trajectories~\cite{wang2024motionctrl,he2025cameractrl,he2025cameractrl2,sun2026worldplay}.
They retain spatial context through implicit feature memories~\cite{xiao2025worldmem,yu2026memlearner,xu2026ucm,dou2026slotmemory} or explicit 3D reconstructions~\cite{ren2025gen3c,li2025vmem,zhang2026worldstereo}.
Maintaining long-term consistency across occlusion and scene revisits nevertheless remains challenging.

Emerging code-driven video generation models express coarse 3D geometry and layouts as programs, reserving video models for generative rendering~\cite{chen2026codeworld,fang2026coder,huang2026programmableworld,chi2026agentgarten,wang2026videocoder,zhang2026matrixgame4}.
Separating executable state from visual synthesis improves controllability, but object appearance can still drift under motion, rotation, and exit--re-entry events~\cite{alayalab2026prowbench}.
Renderers such as EdenLive~\cite{huang2026edenlive} leave object associations implicit, relying on visual training data to learn them.
We attribute this gap to missing explicit object-level correspondence in positional encoding and propose InstRoPE, which encodes persistent instance identity and 6-DoF camera-to-anchor transforms relative to fixed object anchors.

\subsection{Geometric Positional Encoding}
Rotary position embeddings (RoPE)~\cite{su2021roformer,heo2024ropevit} encode relative token coordinates in language and vision transformers.
Projective Positional Encoding (PRoPE)~\cite{li2025prope} builds on geometry-aware attention~\cite{miyato2024gta}, using projection matrices built from intrinsics and extrinsics to encode relative camera frusta in attention.
Subsequent formulations refine ray representations~\cite{griffiths2026rore,zhang2026ucpe,xie2026raynova}, depth and surface correspondence~\cite{xie2026urope,wu2026rayrope,jin2026crepe,kim2026worldrope,gao2026hrope}, and rotation--translation parameterization~\cite{kenney2026dppe,qiao2026merope}.
ReRoPE~\cite{li2026rerope}, ReDirector~\cite{park2026redirector}, and StereoWorld~\cite{sun2026stereoworld} apply geometry-aware rotary encodings to video generation, enabling precise camera trajectory following.
WorldPlay~\cite{sun2026worldplay} and UCM~\cite{xu2026ucm} further strengthen world-model memory through temporal RoPE reindexing and time-aware positional warping, respectively.
These camera-oriented approaches primarily encode viewing geometry.
Related rotary designs also support motion-cue anchoring and entity conditioning~\cite{chen2026stance,yang2026oneshot,girish2026cineorchestra}.
We reformulate geometric positional encoding as a native object anchor for instance-centric generative modeling.
Our InstRoPE associates each token with its corresponding object surface through persistent instance identity and fixed anchor coordinates, achieving state-of-the-art object consistency.

%% file: sec/report/3_dataset.tex
\section{HyperScene Dataset}
\label{sec:dataset}

Indoor scene datasets with complete, independent instance meshes remain limited in scene count and size~\cite{fu2021front,khanna2024hssd}.
MolmoSpaces~\cite{kim2026molmospaces} and InternScenes~\cite{zhong2025internscenes} expand scene collections through synthesis, but synthetic scene diversity remains constrained by source assets and generation priors~\cite{yang2024holodeck}.
To build HyperScene, we collect artist-modeled scenes from Sketchfab, model additional scenes, and label their instance meshes (Secs.~\ref{sec:scene_acquisition}--\ref{sec:mesh_instance_labeling}).
We plan camera trajectories, annotate captions, and simulate object motion to produce paired control and RGB videos (Secs.~\ref{sec:trajectory_generation}--\ref{sec:video_rendering_caption_synthesis}).
We then report the distribution of scenes and objects and compare its coverage with that of other indoor datasets (Sec.~\ref{sec:dataset_summary}).

\begin{figure}[htbp]
    \centering
    \includegraphics[width=\textwidth,trim=253.5bp 1304.8bp 410bp 163.1bp,clip,height=.72\textheight,keepaspectratio]{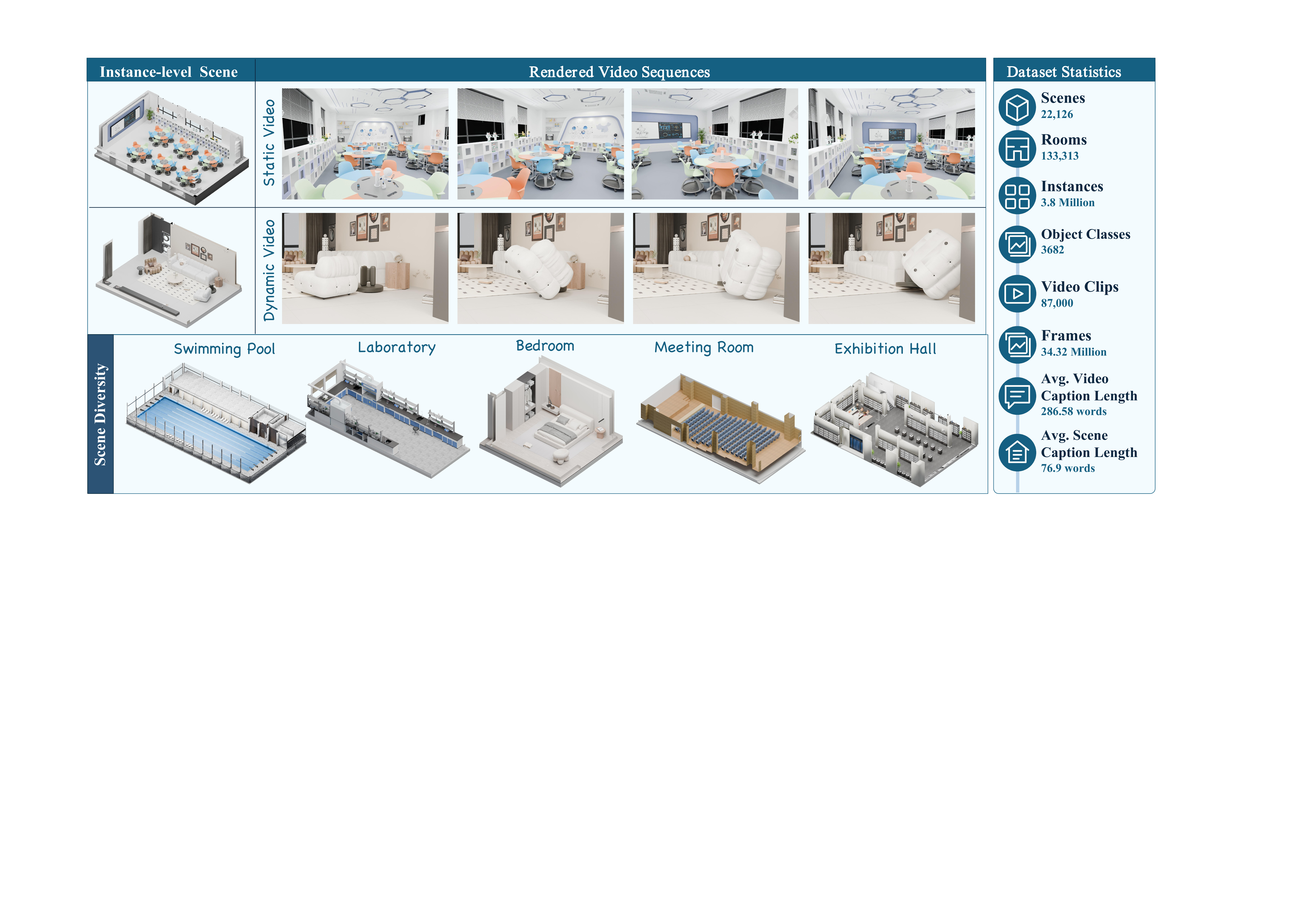}
    \caption{\textbf{HyperScene dataset overview.} HyperScene has the largest collection of real artist-modeled indoor scenes and object instances, spanning diverse scene and object categories.}
    \label{fig:dataset_samples}
\end{figure}

\subsection{Raw 3D Scene Acquisition}
\label{sec:scene_acquisition}

HyperScene combines artist-modeled scenes from Sketchfab with manually modeled environments.
Following prior 3D asset collection efforts~\cite{deitke2023objaverse,deitke2023objaversexl}, we gathered candidate scenes from Sketchfab.
The collected scenes undergo filtering, mesh cleanup, and collision checking, followed by manual repair, additional modeling, and quality control by professional artists.

\begingroup\frenchspacing
We process candidate Sketchfab scenes in five steps.
\mbox{(1)\,\textit{Outdoor filtering.}} We use Qwen3-VL-32B~\cite{qwen2025qwen3vl32b} to keep only indoor scenes based on a rendered top-down view of each candidate.
\mbox{(2)\,\textit{Completeness filtering.}} We use Gemini 2.5 Flash~\cite{google2025gemini25flash} to remove incomplete buildings based on front, back, left, right, and top-down views.
\mbox{(3)\,\textit{Geometry filtering.}} We remove scenes with corrupted meshes or visible rendering artifacts~\cite{roberts2021hypersim}.
\mbox{(4)\,\textit{Mesh cleanup.}} We reduce local surface noise while preserving edges~\cite{fleishman2003bilateral} and remove isolated faces or spatially detached fragments~\cite{chen2026sam3d}.
\mbox{(5)\,\textit{Collision checking.}} We detect unintended intersections between objects or with architectural surfaces.
We hired 30 professional artists to repair remaining defects in the Sketchfab scenes and adjust object placements to resolve detected collisions.
We also commissioned these artists to model additional environments from scratch, drawing on their own ideas and professional experience.
Five additional artists oversaw quality control and scene diversity across the collection.
\par
\endgroup

\subsection{Mesh Instance Labeling}
\label{sec:mesh_instance_labeling}

Artists model objects using part-level units, which we call \emph{atoms}, for easier editing, reuse, material and texture control, level of detail (LoD), and physics simulation.
This requires an annotation pipeline for unified instance annotation.
To accelerate manual annotation, we built an atom-based semi-automatic annotation platform, providing a 3D viewer with additional recommended viewpoints generated by a greedy viewpoint selection algorithm to maximize coverage of scene units.
Once an annotator completes an instance, the platform translates it into a template to identify very similar objects, considering that artists reuse models (chairs around a dining table) or make minor adjustments to a common template (books on a bookshelf). The platform matches other objects to the template by comparing the shapes and relative arrangement of their atoms. For atom $i$, we define its description feature as
\begin{equation}
\mathbf f_i=\left[n_i,\ s_i,\ \operatorname{tr}(\mathbf C_i),\
\|\mathbf C_i\|_F,\ \det(\mathbf C_i)\right],
\label{eq:atom_descriptor}
\end{equation}
where $n_i$ denotes its triangle count, $s_i$ its surface area, and $\boldsymbol\mu_i$ and $\mathbf C_i$ the mean and covariance of its triangle-corner coordinates, including repeated vertices.

\paragraph{Annotation interface.}
The platform provides a 3D viewer in which annotators select all atoms belonging to the same object and label them with one automatically assigned instance ID.
Annotators follow recommended viewpoints to work through the scene, switch to an instance-centered view to inspect individual components, and enter a first-person walkthrough mode to examine occluded regions or revisit areas left unclear by the recommended views.
Combining instance inspection with scene-wide exploration helps identify missing atoms and overlooked instances.
Annotators can hide completed annotations to expose the remaining geometry, with additional close-up views for small instances on supporting surfaces.
Walls, floors, and ceilings are excluded from instance annotations.

\paragraph{Viewpoint recommendation.}\leavevmode\par

\textbf{(1)~Target selection.} We form connected groups of the current segmentation units using their bbox centers and a horizontal neighborhood radius of $1.5$\,m. We prioritize groups with more units, retain at most $14$ local targets, and add a scene-center target. This step uses the current segmentation and does not require completed manual instance annotations.

\textbf{(2)~Candidate cameras.} For each target, we sample $24$ horizontal azimuths at $1.5$\,m above the floor. We estimate viewing distance from the target extent and field of view and test multiple distances from far to near. We retain positions inside the room's horizontal convex hull and use nearby face orientations to reject cameras suspected to lie inside solid geometry.

\textbf{(3)~Visibility estimation.} After frustum culling, we cast rays to up to $6$ face centroids per unit. A sample is visible when the ray's first hit belongs to that unit. A unit enters the view's coverage set when at least $20\%$ of its samples are visible, requiring at least $2$ visible samples when $6$ are tested.

\textbf{(4)~Coverage selection.} We select the view covering the most units not yet covered:
\begin{equation}
    v^\star=\mathop{\arg\max}_{v}
    \left|\mathcal V(v)\setminus\mathcal C\right|,
    \label{eq:supp_viewpoint_greedy_coverage}
\end{equation}
where $\mathcal V(v)$ is the set of units visible from view $v$ and $\mathcal C$ is the set covered by selected views. We repeat until all units are covered, no additional coverage is obtained, or the default limit of $12$ regional views is reached.

\textbf{(5)~Small-object close-ups.} We identify tabletop groups of small units using horizontal support surfaces, unit sizes, and spatial proximity. We generate close-up views for small objects that are difficult to recognize from distant views and append them to the recommendation list in addition to the regional views.

\paragraph{Candidate atom selection.}
For a candidate atom $i$ and a template atom $j$, let $n_i$ and $n_j$ denote their triangle counts. We require
\begin{equation}
|n_i-n_j|\leq0.15(n_i+n_j).
\label{eq:atom_count_match}
\end{equation}
For each remaining descriptor component $q$---surface area, covariance trace, Frobenius norm, or determinant---we require
\begin{equation}
|q_i-q_j|\leq\tau_q\bigl(|q_i|+|q_j|+\epsilon\bigr),
\label{eq:atom_feature_match}
\end{equation}
where $q_i$ and $q_j$ are the candidate and template feature values, respectively, and $\epsilon=10^{-9}$. We set $\tau_q$ to $0.12$ for surface area and covariance trace, $0.15$ for the Frobenius norm, and $0.25$ for the determinant. Both conditions must hold for an atom pair to be retained as a candidate match.

\paragraph{Template matching and propagation.}
Let $T$ index the template atoms and $\boldsymbol\mu_i$ denote the mean of atom $i$'s triangle-corner coordinates, including repeated vertices. With $\bar{\boldsymbol\mu}_T$ denoting the mean of the template's atom centers, we set
\begin{equation}
R_T=\max\left(0.1,\ \max_{i\in T}
\|\boldsymbol\mu_i-\bar{\boldsymbol\mu}_T\|_2\right).
\label{eq:atom_template_radius}
\end{equation}
Starting from the template atom with the fewest candidates, we search within radius $3R_T$ of each candidate anchor and greedily match the remaining atoms to distinct candidates with compatible features and relative layout:
\begin{equation}
\bigl|\|\boldsymbol\mu_i-\boldsymbol\mu_j\|_2
-\|\boldsymbol\mu_{\pi(i)}-\boldsymbol\mu_{\pi(j)}\|_2\bigr|
\leq\max(0.05,0.12R_T),
\label{eq:atom_layout_match}
\end{equation}
Here $\pi$ maps template atoms to candidates. Distances use scene-coordinate units, and the layout constraint is checked against every previously matched atom.
We retain complete matches and reject groups containing only part of an existing instance. Annotators review the highlighted matches and label them in a batch, assigning each accepted object its own instance ID.

\subsection{Trajectory Generation}
\label{sec:trajectory_generation}

Having obtained an instance-level 3D scene, we then generate walkthrough camera trajectories. We first compute a navigation mesh to identify traversable regions and initialize each trajectory at a safe viewpoint with sufficient clearance from scene geometry. A greedy coverage algorithm then routes the camera to increase scene coverage and observe as many complete objects as possible. Finally, Laplacian smoothing of camera positions and gradual orientation updates produce the final trajectories.

\paragraph{Traversable space.}
Using a slope threshold, we identify approximately horizontal mesh faces, group floor surfaces by height, and rasterize each layer into a heightfield. We remove cells blocked within a vertical occupancy band above the floor. A Euclidean distance transform then excludes cells with insufficient navigation clearance, removing narrow passages. We connect neighboring cells only when their height difference meets the maximum-step constraint. After removing small disconnected regions, we triangulate the retained cells to form a navigation mesh.

\paragraph{Safe viewpoints.}
We place candidate camera centers above the navigation mesh and adjust their heights according to the local ceiling and mesh clearance. After rejecting unsafe positions, we connect the retained positions into a navigation graph. Let $\mathbf e_i$ denote a camera center and $d_i=\min_{\mathbf x\in\mathcal M}\|\mathbf e_i-\mathbf x\|_2$ its distance to the scene surface $\mathcal M$. To favor routes through open space, we assign a clearance penalty $p_i$ to each position and weight adjacent edges by distance and clearance:
\begin{equation}
 p_i=1+\lambda_c\left[\max\left(0,1-\frac{d_i}{d_\star}\right)\right]^2,
 \qquad c_{ij}=\|\mathbf e_i-\mathbf e_j\|_2\frac{p_i+p_j}{2},
 \label{eq:trajectory_graph_cost}
\end{equation}
Here, $d_\star$ is the preferred clearance and $\lambda_c$ controls the penalty near surfaces.

\paragraph{Routes for instance coverage.}
We next select waypoints that cover scene instances. Let $V_{im}\in\{0,1\}$ indicate whether position $i$ can observe instance $m$, and let $\mathcal U$ contain the instances that remain uncovered. At each iteration, we prioritize an uncovered instance visible from the fewest candidate positions:
\begin{equation}
 m^\star=\mathop{\arg\min}_{m\in\mathcal U:\,\sum_i V_{im}>0}\sum_i V_{im},
 \label{eq:trajectory_coverage_seed}
\end{equation}
We greedily add uncovered instances whose visible-position sets overlap the current viewing region and select waypoints within the corresponding navigation cells. Randomized farthest-point sampling spreads these waypoints across the region, while nearest-neighbor ordering and local tour refinement set their visit order. We connect consecutive waypoints using Dijkstra search~\cite{dijkstra1959graphs} on the weighted graph, penalizing reused edges to reduce repeated traversal.

\paragraph{Trajectory refinement.}
We convert the route into a smooth camera trajectory using Laplacian updates. After each pass, we check mesh clearance and blend unsafe positions back toward the previous safe route. During temporal sampling, we allocate more time to regions containing many instances and bound displacement between consecutive frames. The camera looks ahead along the route, with smoothed orientation changes to avoid abrupt turns. After sampling the poses, we repair remaining clearance violations and evaluate instance coverage using the rendering frustum. We update the uncovered set and repeat planning until the coverage criterion or trajectory budget is reached, recording any remaining coverage gaps.

\subsection{Hierarchical Caption Annotation}
\label{sec:caption_annotation}

We next synthesize hierarchical captions using Gemini 2.5 Flash~\cite{google2025gemini25flash} to support downstream tasks.
For each instance, we input four renders of the object alone and two scene renders showing its surroundings and location to describe its category, shape, and parts and determine whether it is movable.
For each room, we input a top-down render, two cutaway renders, a floor-plan image, and the room's instance category labels to describe its function and contents.
For each scene, we input whole-scene and floor renders together with room captions to describe its overall context.

\subsection{Object Motion Simulation}
\label{sec:object_motion_simulation}

To enrich the data for training general instance-centric video renderers, we use physics-based simulation to synthesize dynamic video content.
We use the movability annotations from the hierarchical captions to select nearby movable instances. We exclude structural instances, non-rigid objects, objects fixed to walls or floors, and excessively large objects.
We simulate the selected instances in PyBullet~\cite{coumans2021pybullet}, following Kubric~\cite{greff2022kubric}. We group attached components into rigid units and simulate supported instances separately so that they can respond when their supports move. Dynamic collision geometry is approximated through convex decomposition, while the surrounding scene provides the static obstacles. The simulation accounts for gravity, friction, and restitution.

We initiate motion at staggered timesteps and sample linear and angular velocities. Before committing to a motion, we test candidate directions in short simulations and favor those that produce substantial movement or interaction with nearby instances.
We then assess the simulated motions from the planned camera trajectory and disable motion for objects with insufficient visibility. To include disappearance and reappearance events, we combine instance motion with camera movement or intervening occluders and record the resulting visibility intervals.
We retain the original instance IDs throughout simulation and export the per-frame rigid transformations of moving objects together with the camera poses. These records allow aligned rendering across modalities while preserving instance correspondence through motion, occlusion, and reappearance.

\subsection{Video Rendering and Synthesis}
\label{sec:video_rendering_caption_synthesis}

\begingroup
\widowpenalty=10000
\brokenpenalty=10000
Finally, we render videos along the planned trajectories. GPT-6~\cite{openai2026gpt6astra} assigns light sources to all instances in light-emitting categories.
To make full use of untextured or low-quality scenes, we prompt vision--language models with rendered videos of white 3D models to imagine and describe scene appearance in an arbitrary interior design style.
To augment caption diversity, we use multiple vision--language models, including DeepSeek-V4.1-Flash~\cite{deepseek2026v41flash}, Kimi-K3-Pro~\cite{moonshot2026kimik3}, MiMo-V2.5~\cite{xiaomi2026mimov25}, and Gemini 3.5 Flash~\cite{google2026gemini35flash}.
LynnReal-Omni~\cite{mao2026lynnrealomni} then synthesizes RGB videos from surface-normal videos and captions.
We then extract Canny edges~\cite{canny1986computational} from the surface-normal and generated videos.
Based on visual inspection, we set an empirical edge accuracy threshold of 0.65 and discard results below it, yielding a 62.8\% acceptance rate.
\par
\endgroup

\subsection{Scale, Distribution, and Dataset Comparison}
\label{sec:dataset_summary}

\begin{figure}[htbp]
    \centering
    \begin{tikzpicture}
        \node[inner sep=0pt,anchor=south west] (plots) at (0,0)
            {\includegraphics[width=\linewidth,trim=0 12bp 0 0,clip]{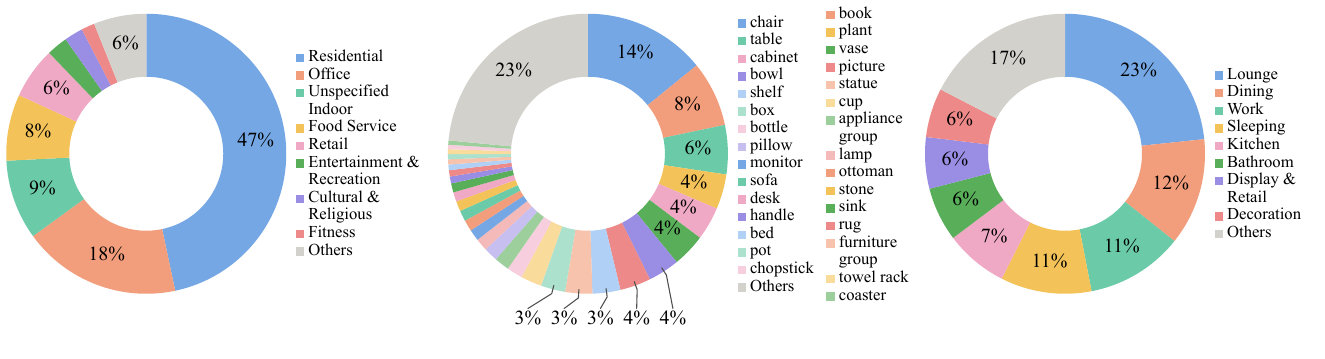}};
        \path (plots.south west) -- (plots.south east)
            node[pos=0.1104,below=0pt]{\textbf{(a)}}
            node[pos=0.4437,below=0pt]{\textbf{(b)}}
            node[pos=0.8038,below=0pt]{\textbf{(c)}};
    \end{tikzpicture}
    \caption{\textbf{HyperScene data distributions.} (a) Scene types. (b) Object categories. (c) Functional zones. Less frequent categories are grouped under \emph{Others}.}
    \label{fig:dataset_distribution}
\end{figure}

HyperScene comprises 22{,}126 artist-modeled indoor scenes with complete instance-level meshes and annotations for 3.8 million objects across 3{,}682 categories, and 87{,}000 rendered videos (Fig.~\ref{fig:dataset_samples}).
The scenes range from homes and offices to shops and restaurants, with functional zones for activities such as dining, working, and sleeping (Fig.~\ref{fig:dataset_distribution}).
Among the datasets in Table~\ref{tab:supp_dataset_comparison}, HyperScene has the most artist-modeled scenes and the highest reported room and object counts.

\input{sec/report/tables/dataset_comparison}

\FloatBarrier

%% file: sec/report/tables/dataset_comparison.tex
\begin{table}[!ht]
    \centering
    \caption{\textbf{Comparison of indoor scene datasets by data source.} Scene counts follow each dataset's reported scene or scan units. \mbox{``-''} indicates an unreported or unconfirmed count. FurniScene reports individual rooms. InternScenes reports both scenes and functional regions, and a scene may contain multiple regions. BVS has 1,000 augmented configurations from 51 source scenes.}
    \label{tab:supp_dataset_comparison}
    \begingroup
    \setlength{\tabcolsep}{4pt}
    \renewcommand{\tabularxcolumn}[1]{m{#1}}
    \newcommand{\dsvna}{-}
    \newcommand{\dsvnovid}{$\times$}
    \begin{tabularx}{\textwidth}{@{}>{\hsize=1.13\hsize\raggedright\arraybackslash}X>{\hsize=.87\hsize\raggedright\arraybackslash}Xrrrrr@{}}
    \toprule
    Dataset & Data source & Scenes & \shortstack[b]{Rooms /\\Regions} & Objects & Categories & \shortstack[b]{Rendered\\Frames} \\
    \midrule
    Aria Synthetic Env.~\cite{ase_dataset} & Procedural & 100,000 & \dsvna & $\sim$8,000 & 29 & 58M+ \\
    \midrule
    BVS~\cite{bvs2024} & Artist Design & 51 & \dsvna & 6,685 & 1,937 & \dsvnovid \\
    3D-FRONT~\cite{fu2021front} & Artist Design & 6,813 & 44,427 & 13,151 & 43 & \dsvnovid \\
    FurniScene~\cite{furniscene2024} & Artist Design & \dsvna & 111,698 & 39,691 & 89 & \dsvnovid \\
    Hypersim~\cite{roberts2021hypersim} & Artist Design & 461 & \dsvna & $\sim$58,000 & 40 & 77,400 \\
    HSSD-200~\cite{khanna2024hssd} & Artist Design & 211 & \dsvna & 18,656 & 466 & \dsvnovid \\
    \midrule
    LASA~\cite{lasa2024} & Real Capture & 920 & \dsvna & 10,412 & 17 & \dsvnovid \\
    CAD-Estate~\cite{cadestate2023} & Real Capture & 19,512 & \dsvna & 100,882 & 49 & \dsvnovid \\
    Scan2CAD~\cite{scan2cad2019,metascenes2025} & Real Capture & 1,506 & 706 & 14,225 & 35 & \dsvnovid \\
    \midrule
    \multirow{4}{*}{InternScenes~\cite{zhong2025internscenes}}
        & Artist Design & \dsvna & $\sim$27,100
        & \multirow{4}{*}{$\sim$1.96M} & \multirow{4}{*}{288} & \multirow{4}{*}{\dsvnovid} \\
        & Procedural & \dsvna & $\sim$11,500 & & & \\
        & Real Capture & \dsvna & $\sim$9,800 & & & \\
        & Total & $\sim$39,900 & $\sim$48,400 & & & \\
    \addlinespace[5pt]
    \multirow{3}{*}{MolmoSpaces~\cite{kim2026molmospaces}}
        & Procedural & $\sim$232,000 & \dsvna
        & \multirow{3}{*}{$\sim$130,000} & \multirow{3}{*}{$\sim$2,800} & \multirow{3}{*}{\dsvnovid} \\
        & Artist Design & 120 & \dsvna & & & \\
        & Total & $\sim$232,000 & \dsvna & & & \\
    \midrule
    \rowcolor{cvprblue!10}
    \textbf{HyperScene (Ours)} & \textbf{Artist Design} & \textbf{22,126} & \textbf{133,313} & $\boldsymbol{\sim}$\textbf{3.8M} & \textbf{3,682} & \textbf{34.32M} \\
    \bottomrule
    \end{tabularx}
    \endgroup
\end{table}

%% file: sec/report/3_method.tex
\section{Method}
\label{sec:method}

Object Anchor renders video from a prescribed 3D scene and camera trajectory (Sec.~\ref{sec:problem_formulation}).
We assign visual tokens to fixed object anchors and encode instance identity and camera-to-anchor geometry in separate attention channels (Sec.~\ref{sec:instrope}).
A residual attention block integrates this encoding into the pretrained DiT (Sec.~\ref{sec:architecture_training}).

\subsection{Problem Formulation}
\label{sec:problem_formulation}

Recent advances in commercial coding models, such as GPT-6 Astra~\cite{openai2026gpt6astra} and Claude Fable 5.1~\cite{anthropic2026fable51}, motivate a new path toward world models: \emph{3D modeling with generative video rendering}~\cite{chi2026agentgarten,wang2026videocoder}.
Let $s_i$ denote the scene state, including object geometry and poses, at frame $i$.
The observing camera is specified by its normalized intrinsic matrix $\mathbf K_i$ and world-to-camera transform $\mathbf T_i^{cw}\in\mathrm{SE}(3)$.
A conventional renderer $h$ produces a geometry condition $c_i$, and a generative video renderer $R_\theta$ synthesizes the target video $X$ from the full conditioning input $\mathcal C$:
\begin{equation}
    c_i=h(s_i,\mathbf K_i,\mathbf T_i^{cw}),\qquad X=R_\theta(\mathcal C),
    \label{eq:generative_rendering}
\end{equation}
where $C=(c_1,\ldots,c_F)$ is the control video with $F$ frames.
The full input $\mathcal C$ comprises $C$, an optional first-frame appearance reference $x_0$, a text prompt $y$, and the camera and instance metadata used by InstRoPE below.
The scene states and camera poses specify geometry and motion, while $x_0$ and $y$ guide visual appearance.
The fundamental challenge is to maintain object consistency while following prescribed camera trajectories across diverse scenarios.

\begin{figure}[htbp]
    \centering
    \includegraphics[width=\textwidth,trim=43.2bp 79.8bp 26.9bp 80.4bp,clip,height=.72\textheight,keepaspectratio]{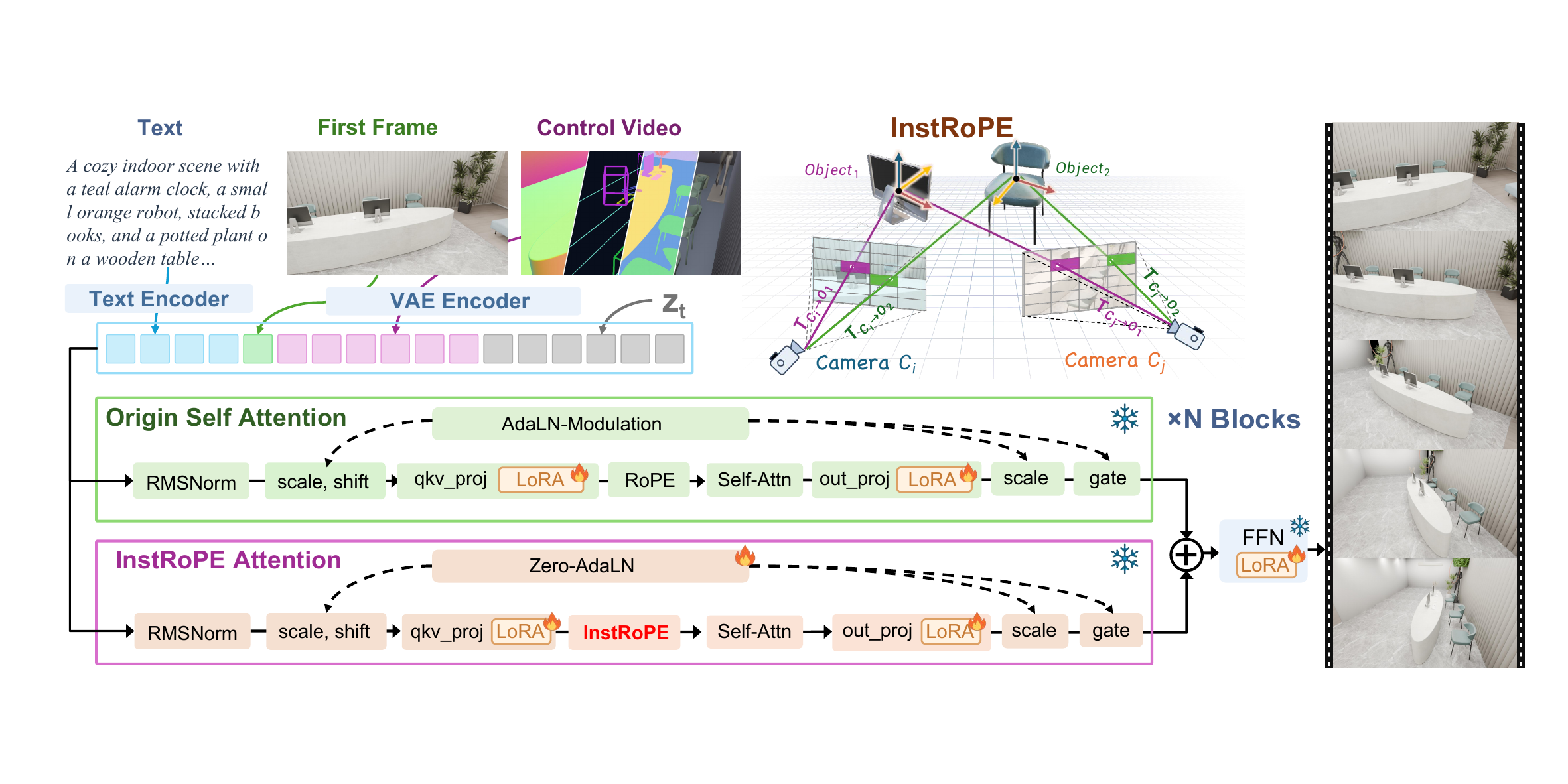}
    \captionsetup{skip=5pt}
    \caption{\textbf{Overview of Object Anchor.} The native and InstRoPE attention blocks adapt frozen projections with LoRA. The InstRoPE block uses independent QKV projections and trainable Zero-AdaLN modulation.}
    \label{fig:framework}
\end{figure}

\subsection{Instance Positional Encoding}
\label{sec:instrope}

Given a 3D scene and a camera trajectory, we know each object's 3D position and orientation before video generation.
We use the first-frame camera coordinate system as the world coordinate system.
Each object's anchor origin is its centroid at the first video frame, expressed in world coordinates.
We define its axes using the object's first-frame 3D bbox: the $y$-axis follows the bbox's upward edge, the $x$-axis follows the longer horizontal edge, and the $z$-axis completes a right-handed coordinate system.
The anchor remains fixed throughout the sequence, including during object motion (Fig.~\ref{fig:framework}).
Let $\mathbf T_m^{wo}\in\mathrm{SE}(3)$ map from the fixed anchor coordinates of instance $m$ to world coordinates.

A visual token $t$ in frame $i(t)$ corresponds spatially to a $p\times p$ pixel patch.
Each pixel is assigned to the object visible at that pixel in the rendered scene.
We assign the token to instance $m(t)$, which occupies the largest number of pixels in the patch.

Following the lifted projection notation of PRoPE~\cite{li2025prope}, we express each view relative to the instance anchor through
\begin{equation}
    \widetilde{\mathbf P}_{i,m}=
    \begin{bmatrix}
        \mathbf K_i & \mathbf 0\\
        \mathbf 0^\top & 1
    \end{bmatrix}
    \mathbf T_i^{cw}\mathbf T_m^{wo},
    \label{eq:instance_geometry}
\end{equation}
Here, translations use a common scene length scale.
The inverse of $\mathbf T_i^{cw}\mathbf T_m^{wo}$ is the camera pose in the anchor coordinate system.

For identity encoding, each object has an instance ID $s_m\in\{0,\ldots,M-1\}$, with ID $0$ reserved for background.
During training, we assign distinct instance IDs randomly without replacement for each sample.
The instance ID is shared across all control and target observations of the same instance, providing a persistent identity cue without associating an ID with a fixed semantic category.
Using the RoPE formulation~\cite{su2021roformer}, we define the identity rotation over $d_{\mathrm{id}}$ channels as $\mathbf R_t^{\mathrm{id}}=\mathbf R^{d_{\mathrm{id}}}_{\Theta,s_{m(t)}}$, where $\Theta$ contains $d_{\mathrm{id}}/2$ angular frequencies, each set to $2\pi/M$ for our identity encoding.
The resulting phase $\phi_m=2\pi s_m/M$ is the angle in radians used to rotate each two-dimensional pair of identity channels.

Following PRoPE's block-diagonal construction, we place the geometry and identity operators in separate channel blocks:
\begin{equation}
    \mathbf D_t=\operatorname{diag}\!\left(
        \mathbf D_t^{\mathrm{proj}},
        (\mathbf R_t^{\mathrm{id}})^\top,
        \mathbf I
    \right),
    \label{eq:instance_operator}
\end{equation}
where $\mathbf D_t^{\mathrm{proj}}=\mathbf I_{d_{\mathrm{proj}}/4}\otimes\widetilde{\mathbf P}_{i(t),m(t)}$ repeats the $4\times4$ projection across $d_{\mathrm{proj}}$ geometry channels, and $\mathbf I$ leaves the remaining channels unchanged.
The geometry and identity encodings are independent.

\begingroup
\setlength{\intextsep}{2pt}
\setlength{\columnsep}{12pt}
\setlength{\rightskip}{0pt plus 1.5em}
\begin{wrapfigure}[6]{r}{.46\linewidth}
    \centering
    \includegraphics[width=\linewidth,trim=0 7bp 0 5bp,clip]{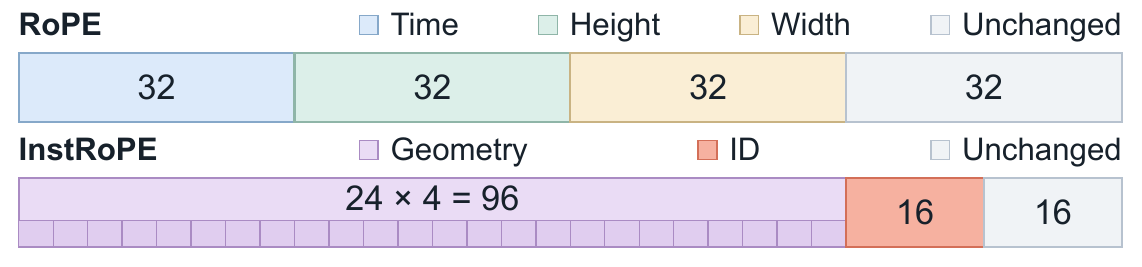}
    \caption{\textbf{Channel allocation.}}
    \label{fig:instrope_head_channels}
\end{wrapfigure}
Figure~\ref{fig:instrope_head_channels} shows a 128-channel MiniMax-H3 attention head.
Standard RoPE uses 32 channels each for time, height, and width, with 32 unchanged.
InstRoPE uses $d_{\mathrm{proj}}=96$ channels for geometry in 24 four-dimensional blocks and $d_{\mathrm{id}}=16$ for instance identity, with 16 unchanged.
\par\endgroup

We additionally adjust the standard RoPE of the reference video in the original branch to align its temporal coordinates with those of the target video~\cite{park2026redirector}.

\subsection{Model Architecture and Training Objective}
\label{sec:architecture_training}

To preserve the pretrained model's distribution, we implement InstRoPE as a residual attention block alongside the original self-attention in each DiT block (Fig.~\ref{fig:framework}).
We apply InstRoPE to the latent tokens of the first-frame image, the rendered control video, and the noisy target video.
We adapt the QKV and output projections in both attention blocks using LoRA~\cite{hu2021lora}, keeping their pretrained weights frozen.
An independent, trainable, zero-initialized AdaLN~\cite{peebles2023dit} modulation head controls the InstRoPE attention block, with its gate suppressing the new residual at initialization.
The two gated contributions are added to the input residual before entering the block's shared FFN with trainable LoRA.
We train the model using the original flow-matching objective~\cite{lipman2022flowmatching}:
\begin{equation}
    \mathcal L_{\mathrm{FM}}(\theta)=
    \mathbb E_{z_0,\epsilon,k}\!\left[
        \left\|v_{\theta}(z_k,k;\mathcal C)-(z_0-\epsilon)\right\|^2
    \right],
    \label{eq:flow_loss}
\end{equation}

%% file: sec/report/4_experiments.tex
\section{Experiments}
\label{sec:experiments}

We train Object Anchor on MiniMax-H3~\cite{minimax2026h3} and Wan2.1-I2V-14B~\cite{wan2025wan} using the HyperScene clips and optimization settings described in Sec.~\ref{sec:exp_training}.
Using surface normals as our 3D condition, we compare both versions with EdenLive~\cite{huang2026edenlive}, AgentGarten~\cite{chi2026agentgarten}, Cosmos3-Nano~\cite{nvidia2026cosmos3}, and H3-Base~\cite{minimax2026h3} on PROWBench~\cite{alayalab2026prowbench} and HyperScene Test.
Section~\ref{sec:exp_evaluation} defines the benchmarks and metrics, and Sec.~\ref{sec:exp_results} reports the quantitative and visual comparisons.

\subsection{Training}
\label{sec:exp_training}

We train Object Anchor on both backbones using all videos in the HyperScene training split except the fly-through sequences.
For videos longer than 5\,s, we uniformly sample frames to construct a 5\,s training clip.
We initialize the new attention block's frozen projections from the pretrained DiT and train its LoRA~\cite{hu2021lora} adapters and independent Zero-AdaLN~\cite{peebles2023dit} head.
For both backbones, we mix static and dynamic videos directly in a single training pool, with no separate sampling by video type.
We train both versions for 6{,}000 optimization steps on 16 NVIDIA H100 GPUs with a batch size of 2 clips per GPU.
We use AdamW~\cite{loshchilov2019adamw} with learning rate $10^{-4}$, weight decay $0.01$, cosine decay, and 1{,}000 warmup steps.

\subsection{Evaluation}
\label{sec:exp_evaluation}

For the evaluation in Table~\ref{tab:main_results}, we use surface normals and the first frame as inputs to our model.
We run all baselines with their officially recommended inference scripts and conditioning inputs.

We evaluate on PROWBench's Verified-FF and Long-horizon settings and the held-out HyperScene test set.
We uniformly subsample the 30\,s Long-horizon videos to 15\,s.
The HyperScene test set consists of 100 scenes with one 15\,s trajectory per scene: 30 static-scene videos, 40 fixed-camera videos with moving objects, and 30 videos with both camera and object motion.
We calculate and report metrics following PROWBench~\cite{alayalab2026prowbench}.
The six columns Ent., Cam., Vis., Tem., Text, and Mem. assess object placement, camera following, frame quality, temporal coherence, prompt adherence, and consistency after reappearance, respectively.
Within PROWBench, Memory is supported only in Long-horizon and Text only in Verified-FF.

\subsection{Results}
\label{sec:exp_results}

\begin{figure}[t]
    \centering
    \includegraphics[width=\linewidth,trim=4bp 182bp 0bp 10bp,clip]{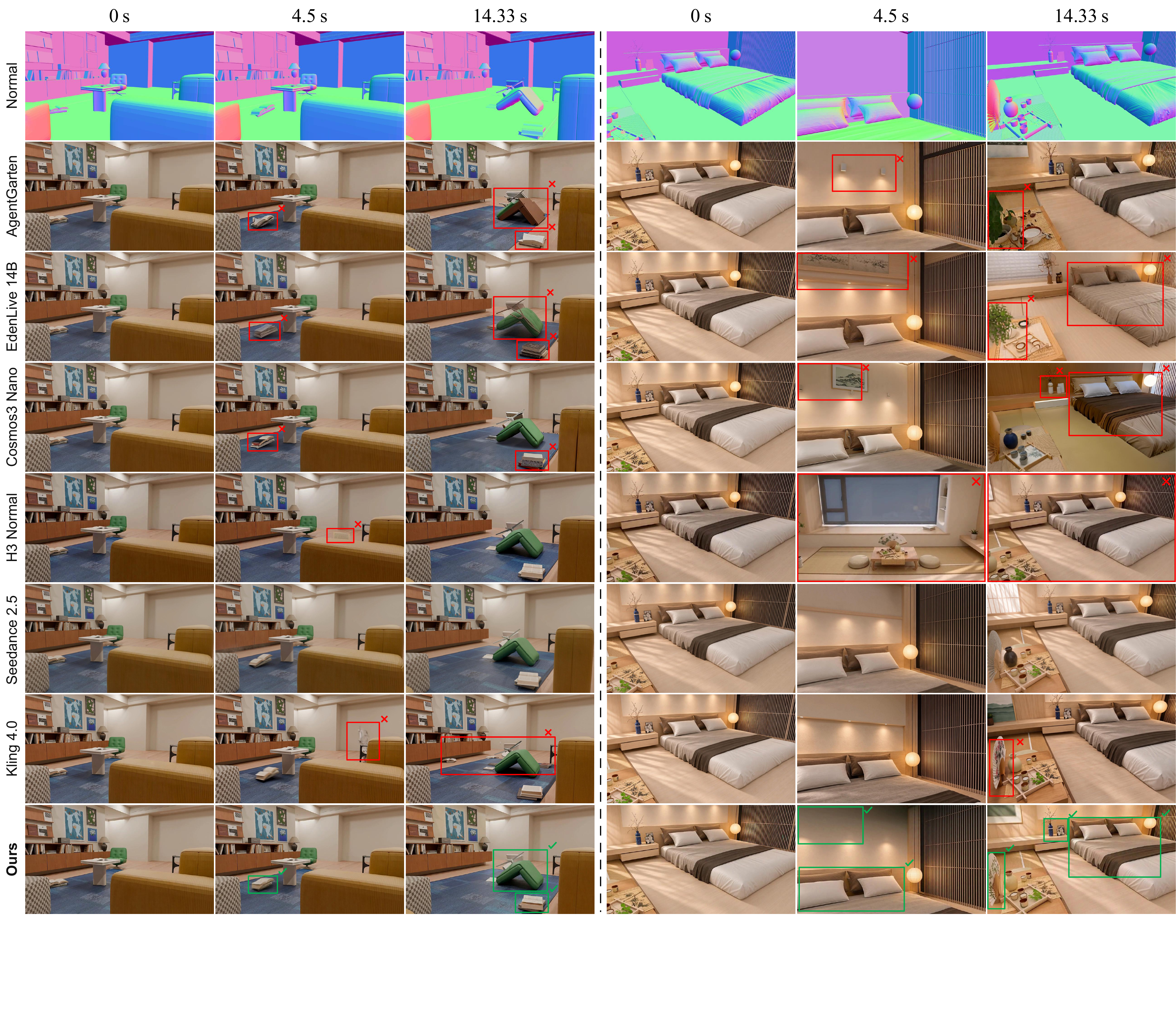}
    \caption{\textbf{Object consistency and camera following.} Full-frame red borders indicate camera misalignment; local red boxes indicate object inconsistencies. Green boxes and check marks indicate preserved regions.}
    \label{fig:exp_qualitative}
\end{figure}

Object Anchor with MiniMax-H3 achieves state-of-the-art overall performance among the open-source models evaluated on PROWBench and HyperScene Test (Table~\ref{tab:main_results}).
The gains in object consistency are particularly clear in entity location and Memory, which measure whether objects appear where prescribed and retain their appearance when they return to view.
Object Anchor also leads on temporal consistency and camera following across the evaluation settings.
In Fig.~\ref{fig:exp_qualitative}, Object Anchor preserves the chair's green upholstery as the chair topples onto the living-room rug (left). AgentGarten renders part of the fallen chair brown, and Kling 4.0~\cite{kuaishou2026kling4} introduces a white object beside the yellow armchair.
In the bedroom (right), Object Anchor follows the camera from a wide shot to a close-up of the headboard and back, as do Seedance 2.5~\cite{bytedance2026seedance25} and Kling 4.0. When the wider view returns, the bed retains its white pillows and brown runner.
Both sequences extend beyond the duration of the training clips. Section~\ref{sec:more_results} presents four further comparisons.

\input{sec/report/tables/main_results}

%% file: sec/report/tables/main_results.tex
\begin{table}[!ht]
    \centering
    \caption{\textbf{Main comparison on PROWBench and HyperScene Test.} Ours (MiniMax-H3) achieves SOTA performance in entity location, temporal consistency, camera following, and memory among open-source models.}
    \label{tab:main_results}

    \noindent\textbf{PROWBench (Verified-FF)}\par\nopagebreak\smallskip
    \begin{tabular*}{\linewidth}{@{\extracolsep{\fill}}l*{5}{c}>{\columncolor{black!7}}c@{}}
        \toprule
        Method & Ent. $\uparrow$ & Cam. $\uparrow$ & Vis. $\uparrow$ & Tem. $\uparrow$ & Text $\uparrow$ & Avg $\uparrow$ \\
        \midrule
        EdenLive~\cite{huang2026edenlive} & 75.1 & 93.0 & 61.1 & 96.1 & 25.1 & 70.1 \\
        AgentGarten~\cite{chi2026agentgarten} & 76.0 & 92.2 & \textbf{64.5} & 97.9 & \textbf{25.4} & 71.2 \\
        Cosmos3-Nano~\cite{nvidia2026cosmos3} & 78.1 & 94.5 & 63.5 & 98.5 & 24.2 & \underline{71.7} \\
        H3-Base~\cite{minimax2026h3} & 73.6 & 92.0 & \textbf{64.5} & \underline{98.6} & \underline{25.2} & 70.8 \\
        \midrule
        \textbf{Ours (Wan2.1-14B)}~\cite{wan2025wan} & \underline{79.3} & \underline{94.8} & 61.0 & 98.2 & 24.3 & 71.5 \\
        \textbf{Ours (MiniMax-H3)}~\cite{minimax2026h3} & \textbf{82.6} & \textbf{96.0} & \underline{63.9} & \textbf{99.1} & 25.1 & \textbf{73.3} \\
        \bottomrule
    \end{tabular*}\par

    \medskip

    \noindent\textbf{PROWBench (Long-horizon)}\par\nopagebreak\smallskip
    \begin{tabular*}{\linewidth}{@{\extracolsep{\fill}}l*{5}{c}>{\columncolor{black!7}}c@{}}
        \toprule
        Method & Ent. $\uparrow$ & Cam. $\uparrow$ & Vis. $\uparrow$ & Tem. $\uparrow$ & Mem. $\uparrow$ & Avg $\uparrow$ \\
        \midrule
        EdenLive~\cite{huang2026edenlive} & 67.5 & 67.5 & 62.2 & 96.5 & 56.6 & 63.9 \\
        AgentGarten~\cite{chi2026agentgarten} & 67.8 & 71.3 & 63.7 & 96.6 & 61.3 & 66.8 \\
        Cosmos3-Nano~\cite{nvidia2026cosmos3} & 72.4 & 85.5 & 61.1 & 97.8 & 29.8 & 62.6 \\
        H3-Base~\cite{minimax2026h3} & 47.6 & 60.5 & \textbf{68.3} & \underline{98.2} & 18.8 & 42.3 \\
        \midrule
        \textbf{Ours (Wan2.1-14B)}~\cite{wan2025wan} & \underline{72.7} & \underline{88.3} & 61.5 & 97.4 & \underline{62.5} & \underline{74.5} \\
        \textbf{Ours (MiniMax-H3)}~\cite{minimax2026h3} & \textbf{75.9} & \textbf{92.1} & \underline{67.7} & \textbf{99.2} & \textbf{66.1} & \textbf{78.0} \\
        \bottomrule
    \end{tabular*}\par

    \medskip

    \noindent\textbf{HyperScene Test}\par\nopagebreak\smallskip
    \begin{tabular*}{\linewidth}{@{\extracolsep{\fill}}l*{6}{c}>{\columncolor{black!7}}c@{}}
        \toprule
        Method & Ent. $\uparrow$ & Cam. $\uparrow$ & Vis. $\uparrow$ & Tem. $\uparrow$ & Text $\uparrow$ & Mem. $\uparrow$ & Avg $\uparrow$ \\
        \midrule
        EdenLive~\cite{huang2026edenlive} & 65.9 & 91.2 & 63.8 & 98.8 & \textbf{29.3} & 20.1 & 61.5 \\
        AgentGarten~\cite{chi2026agentgarten} & 64.3 & 89.0 & 63.1 & 98.7 & 28.6 & 17.1 & 60.1 \\
        Cosmos3-Nano~\cite{nvidia2026cosmos3} & 66.3 & 92.2 & \underline{64.3} & 98.6 & 28.9 & 29.0 & 63.2 \\
        H3-Base~\cite{minimax2026h3} & 62.1 & 74.2 & 63.4 & \underline{98.9} & 29.0 & 16.7 & 57.4 \\
        \midrule
        \textbf{Ours (Wan2.1-14B)}~\cite{wan2025wan} & \underline{67.3} & \underline{92.7} & 63.7 & 98.8 & 28.8 & \underline{29.6} & \underline{63.5} \\
        \textbf{Ours (MiniMax-H3)}~\cite{minimax2026h3} & \textbf{70.5} & \textbf{95.9} & \textbf{64.6} & \textbf{99.5} & \underline{29.2} & \textbf{67.8} & \textbf{71.3} \\
        \bottomrule
    \end{tabular*}\par
\end{table}

%% file: sec/report/5_ablation.tex
\section{Ablation Studies}
\label{sec:ablation}

We isolate the effects of geometric positional encoding, the 3D control representation, and control--target time alignment (Secs.~\ref{sec:ablation_geometry}--\ref{sec:ablation_time}).
These comparisons use MiniMax-H3, the same HyperScene training data, and 6{,}000 optimization steps, with H3-Base as the standard-RoPE reference.
We then compare two ways to inject InstRoPE (Sec.~\ref{sec:ablation_injection}) and study how performance changes with the number of training videos (Sec.~\ref{sec:supp_scaling_law}) and their mix of static and dynamic scenes (Sec.~\ref{sec:supp_data_composition}).

\providecommand{\ablationpending}{\textcolor{gray}{TBD}}

\begingroup
\setlength{\intextsep}{3pt}
\setlength{\columnsep}{12pt}
\setlength{\rightskip}{0pt plus 1.5em}
\subsection{Geometric Positional Embedding}
\label{sec:ablation_geometry}

\begin{wraptable}{r}{.665\linewidth}
    \captionsetup{hypcap=false}
    \input{sec/report/tables/ablation_geometry}
\end{wraptable}
We compare 6-DoF InstRoPE with a LoRA baseline using standard RoPE, object-local XYZ, PRoPE~\cite{li2025prope}, and RayRoPE~\cite{wu2026rayrope} (Table~\ref{tab:ablation_geometry}).
The XYZ variant encodes each token's object surface point in anchor coordinates using standard RoPE, with 32 channels per axis, 16 for instance ID, and 16 unchanged.
PRoPE relates the projective coordinate systems of camera pairs, while RayRoPE encodes projective rays in query-camera coordinates.
6-DoF InstRoPE improves entity and camera control and Memory while preserving visual and temporal quality.

\Needspace{11\baselineskip}
\subsection{3D Conditioning Representation}
\label{sec:ablation_condition}

\ReportTextPanel{.61}{
Figure~\ref{fig:ablation_condition} compares 3D bboxes, untextured meshes, semantic maps, and surface normals for the same scenes and trajectories. More precise object shapes and visible boundaries improve control (Table~\ref{tab:ablation_condition}).
}{%
\input{sec/report/tables/ablation_condition}
}

\begin{figure}[!hb]
    \centering
    \includegraphics[width=\linewidth]{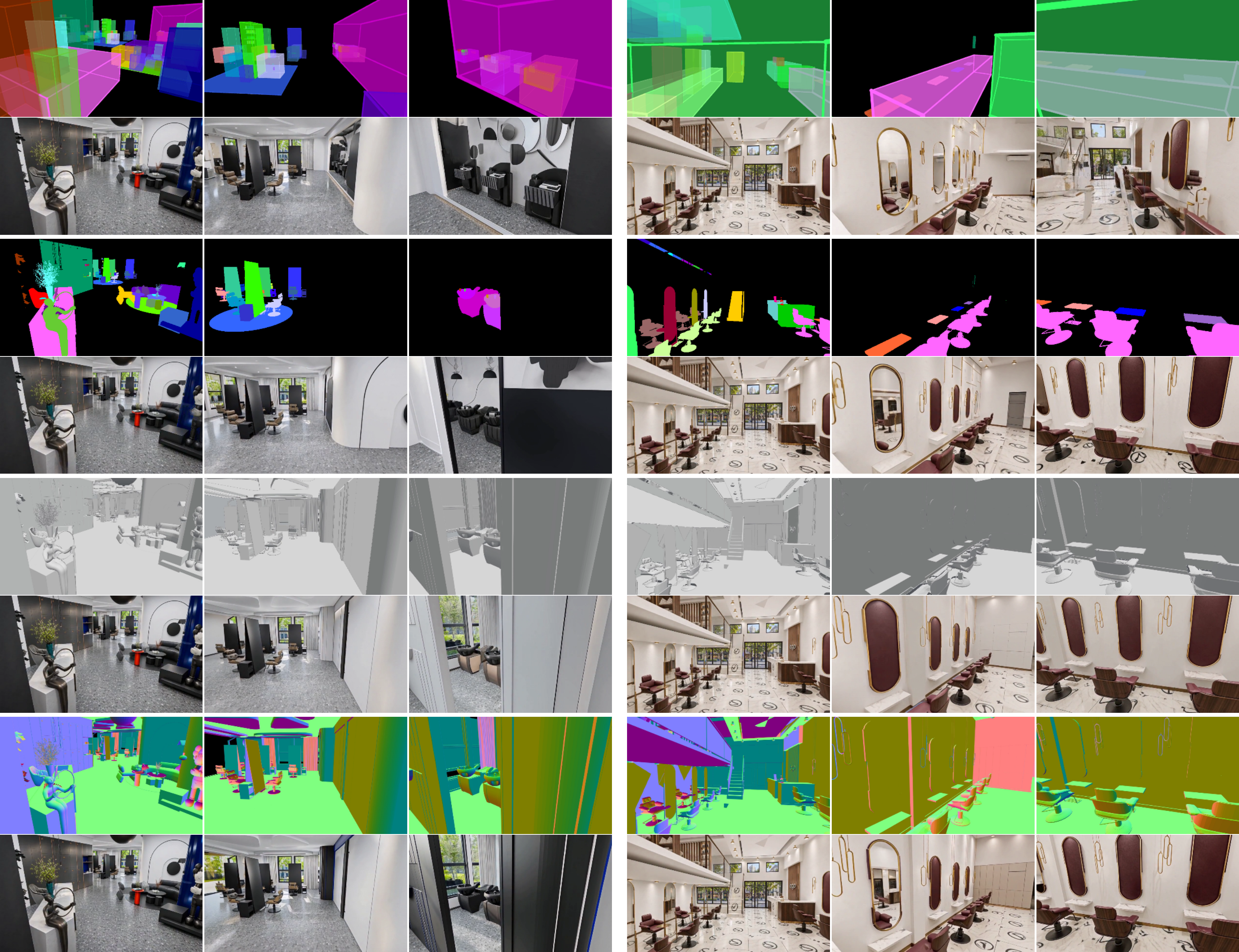}
    \caption{\textbf{Object Anchor supports diverse conditioning representations.} We compare 3D bboxes, untextured meshes, semantic maps, and surface normals for the same scenes and trajectories.}
    \label{fig:ablation_condition}
\end{figure}

\subsection{Time Alignment}
\label{sec:ablation_time}

\ReportTextPanel{.61}{
We ablate the control--target temporal alignment described in Sec.~\ref{sec:instrope}.
Table~\ref{tab:ablation_time} shows that temporal alignment improves camera following by explicitly assigning each control frame to its corresponding target frame.
}{%
\input{sec/report/tables/ablation_time}
}

\Needspace{9\baselineskip}
\subsection{InstRoPE Injection}
\label{sec:ablation_injection}

\begin{wraptable}{r}{.64\linewidth}
    \captionsetup{hypcap=false}
    \input{sec/report/tables/ablation_injection}
\end{wraptable}
We compare the InstRoPE residual attention block in Sec.~\ref{sec:architecture_training} with direct injection into the native attention head.
For direct injection, we extend the original RoPE~\cite{su2021roformer} to InstRoPE by reallocating half of each height, width, time, and unchanged channel group to instance encoding, while retaining the original operations on the other half.
We train this variant with rank-128 LoRA and no separate attention block.
The residual attention block better preserves the pretrained backbone's original distribution and improves control (Table~\ref{tab:ablation_injection}).

\subsection{Scaling with Data Size}
\label{sec:supp_scaling_law}

\ReportTextPanel{.51}{
InstRoPE consistently benefits from more training videos on both MiniMax-H3 and Wan2.1-14B (Fig.~\ref{fig:supp_scaling_law}).
We vary the training set from 5K to 80K videos while keeping the number of training tokens approximately constant (Sec.~\ref{sec:exp_training}).
At every increase in dataset size, the average HyperScene Test score (Sec.~\ref{sec:exp_evaluation}) rises for both backbones.
}{%
\centering
\includegraphics[width=\linewidth]{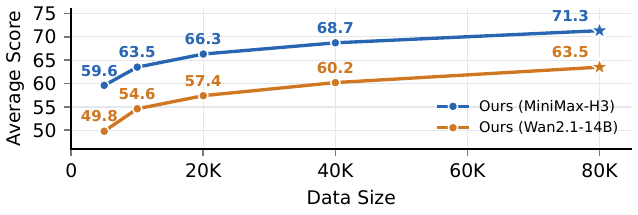}
\captionsetup{margin={.111\linewidth,0pt},skip=5pt}
\captionof{figure}{\textbf{Performance gains from data.} Both backbones gain from more data.}
\label{fig:supp_scaling_law}
}

\subsection{Data Composition}
\label{sec:supp_data_composition}

\begin{wraptable}{r}{.64\linewidth}
    \captionsetup{hypcap=false}
    \input{sec/report/tables/ablation_data_composition}
\end{wraptable}
All baselines and our final model use both static and dynamic videos for training. The baselines train their backbones directly to follow 3D conditions and therefore require dedicated dynamic videos to generalize from static scenes to scenes with moving objects.
InstRoPE establishes object-level correspondence in attention by extending rotary position embeddings with instance identity and the 6-DoF camera-to-anchor transform (Sec.~\ref{sec:instrope}).
Moving the camera around a static rigid object can produce the same change in relative camera-to-object pose as rotating the object. Correspondences learned from static videos can therefore transfer to rotating objects, narrowing the gap between static and dynamic training data.
To assess the role of each data source, we train each variant on 40{,}000 videos for 3{,}000 optimization steps, following the setup in Sec.~\ref{sec:exp_training}.
Table~\ref{tab:supp_data_composition} compares static-only, dynamic-only, and mixed training on HyperScene Test. Across all six metrics, the three runs differ by at most 0.3 points. The 1:1 mixture matches the ratio used for the final model.
\par\endgroup

%% file: sec/report/tables/ablation_geometry.tex
\centering
\captionof{table}{\textbf{Ablation of geometric positional embedding.}}
\label{tab:ablation_geometry}
\begingroup
\setlength{\tabcolsep}{3pt}
\renewcommand{\arraystretch}{1.14}
\begin{tabular*}{\linewidth}{@{\extracolsep{\fill}}l*{6}{c}@{}}
    \toprule
    Encoding & Ent.\,$\uparrow$ & Cam.\,$\uparrow$ & Vis.\,$\uparrow$ & Tem.\,$\uparrow$ & Text\,$\uparrow$ & Mem.\,$\uparrow$ \\
    \midrule
    RoPE~\cite{su2021roformer} & 62.1 & 74.2 & 63.4 & 98.9 & 29.0 & 16.7 \\
    PRoPE~\cite{li2025prope} & 62.7 & 93.0 & 63.2 & 98.9 & 29.2 & 58.8 \\
    RayRoPE~\cite{wu2026rayrope} & 63.5 & 92.6 & 63.8 & 99.4 & 29.3 & 60.1 \\
    InstRoPE (local XYZ) & 68.7 & 95.2 & 64.2 & 99.3 & 28.9 & 65.5 \\
    \textbf{InstRoPE (6-DoF)} & \textbf{70.5} & \textbf{95.9} & \textbf{64.6} & \textbf{99.5} & \textbf{29.2} & \textbf{67.8} \\
    \bottomrule
\end{tabular*}
\endgroup

%% file: sec/report/tables/ablation_condition.tex
\centering
\captionof{table}{\textbf{Comparison of different 3D conditions.}}
\label{tab:ablation_condition}
\begingroup
\setlength{\tabcolsep}{2pt}
\renewcommand{\arraystretch}{1.14}
\begin{tabular*}{\linewidth}{@{\extracolsep{\fill}}l*{6}{c}@{}}
    \toprule
    Condition & Ent.\,$\uparrow$ & Cam.\,$\uparrow$ & Vis.\,$\uparrow$ & Tem.\,$\uparrow$ & Text\,$\uparrow$ & Mem.\,$\uparrow$ \\
    \midrule
    3D bbox & 66.4 & 94.3 & 62.8 & 99.1 & 28.8 & 60.0 \\
    Untextured mesh & 68.2 & 95.6 & 64.4 & 99.5 & 29.0 & 65.5 \\
    Semantic map & 68.4 & 95.1 & 64.8 & 99.4 & 29.4 & 66.3 \\
    \textbf{Surface normal} & \textbf{70.5} & \textbf{95.9} & \textbf{64.6} & \textbf{99.5} & \textbf{29.2} & \textbf{67.8} \\
    \bottomrule
\end{tabular*}
\endgroup

%% file: sec/report/tables/ablation_time.tex
\centering
\captionof{table}{\textbf{Time alignment.} Shared time aids camera control.}
\label{tab:ablation_time}
\begingroup
\setlength{\tabcolsep}{2.25pt}
\renewcommand{\arraystretch}{1.14}
\begin{tabular*}{\linewidth}{@{\extracolsep{\fill}}l*{6}{c}@{}}
    \toprule
    Time Coord. & Ent.\,$\uparrow$ & Cam.\,$\uparrow$ & Vis.\,$\uparrow$ & Tem.\,$\uparrow$ & Text\,$\uparrow$ & Mem.\,$\uparrow$ \\
    \midrule
    RoPE~\cite{su2021roformer} & 67.9 & 94.2 & 64.4 & 99.1 & 29.0 & 65.7 \\
    \textbf{Aligned (Ours)} & \textbf{70.5} & \textbf{95.9} & \textbf{64.6} & \textbf{99.5} & \textbf{29.2} & \textbf{67.8} \\
    \bottomrule
\end{tabular*}
\endgroup

%% file: sec/report/tables/ablation_injection.tex
\centering
\captionof{table}{\textbf{InstRoPE injection.} Residual attention aids control.}
\label{tab:ablation_injection}
\begingroup
\setlength{\tabcolsep}{2.5pt}
\renewcommand{\arraystretch}{1.14}
\begin{tabular*}{\linewidth}{@{\extracolsep{\fill}}l*{6}{c}@{}}
    \toprule
    Injection & Ent.\,$\uparrow$ & Cam.\,$\uparrow$ & Vis.\,$\uparrow$ & Tem.\,$\uparrow$ & Text\,$\uparrow$ & Mem.\,$\uparrow$ \\
    \midrule
    Direct Expand RoPE & 63.4 & 85.6 & 63.1 & 99.1 & 29.2 & 63.0 \\
    \textbf{Additional Attention} & \textbf{70.5} & \textbf{95.9} & \textbf{64.6} & \textbf{99.5} & \textbf{29.2} & \textbf{67.8} \\
    \bottomrule
\end{tabular*}
\endgroup

%% file: sec/report/tables/ablation_data_composition.tex
\centering
\captionof{table}{\textbf{Ablation of training data composition.}}
\label{tab:supp_data_composition}
\begingroup
\setlength{\tabcolsep}{2pt}
\renewcommand{\arraystretch}{1.14}
\begin{tabular*}{\linewidth}{@{\extracolsep{\fill}}l*{6}{c}@{}}
    \toprule
    Data composition & Ent.\,$\uparrow$ & Cam.\,$\uparrow$ & Vis.\,$\uparrow$ & Tem.\,$\uparrow$ & Text\,$\uparrow$ & Mem.\,$\uparrow$ \\
    \midrule
    Static only & 65.1 & \textbf{90.2} & \textbf{64.4} & \textbf{99.1} & 29.0 & 64.2 \\
    Dynamic only & \textbf{65.3} & 89.9 & 64.2 & 98.8 & 28.9 & 64.2 \\
    Static + dynamic (1:1) & 65.2 & 90.1 & \textbf{64.4} & 99.0 & \textbf{29.1} & \textbf{64.4} \\
    \bottomrule
\end{tabular*}
\endgroup

%% file: sec/6_conclusion.tex
\section{Conclusion and Limitations}
\label{sec:conclusion}

We introduce InstRoPE to establishes object-level correspondence by conditioning attention on instance identity and 6-DoF camera-to-anchor transforms. 
We also build HyperScene, which provides artist-modeled indoor scenes with complete instance meshes and annotations for object-centric world modeling and generative video rendering.
Finally, we develop Object Anchor, an instance-centric generative renderer that achieves SOTA object consistency and camera following on PROWBench among open-source models.
Future work will expand HyperScene to outdoor environments and richer object states.
Practical deployment also calls for lower rendering cost and latency, motivating few-step distillation and inference acceleration.
We further plan to investigate causal long-video generation to support longer rollouts while maintaining instance consistency and \mbox{camera following.}

%% file: sec/report/7_more_results.tex
\section{More Results}
\label{sec:more_results}

\begin{figure}[htbp]
    \centering
    \includegraphics[width=\textwidth,pagebox=mediabox,trim=0 575bp 0 41bp,clip]{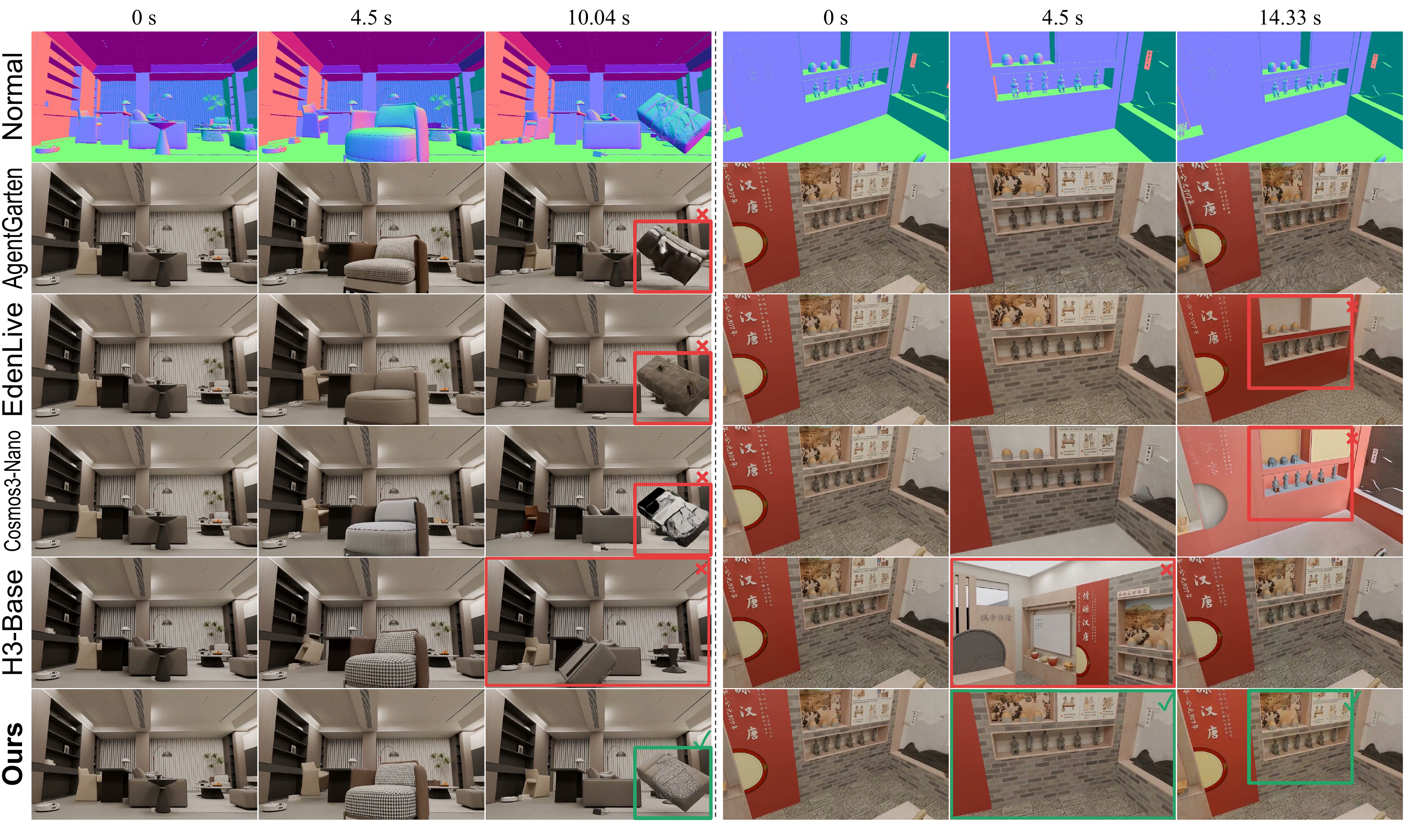}
    \caption{\textbf{Additional qualitative comparisons, cases 1--2.} Object Anchor preserves the tipping chair's upholstery (left) and the shelf and its contents across views (right).}
    \label{fig:comparison_cases_1_2}
\end{figure}

\begin{figure}[htbp]
    \centering
    \includegraphics[width=\textwidth,pagebox=mediabox,trim=0 575bp 0 41bp,clip]{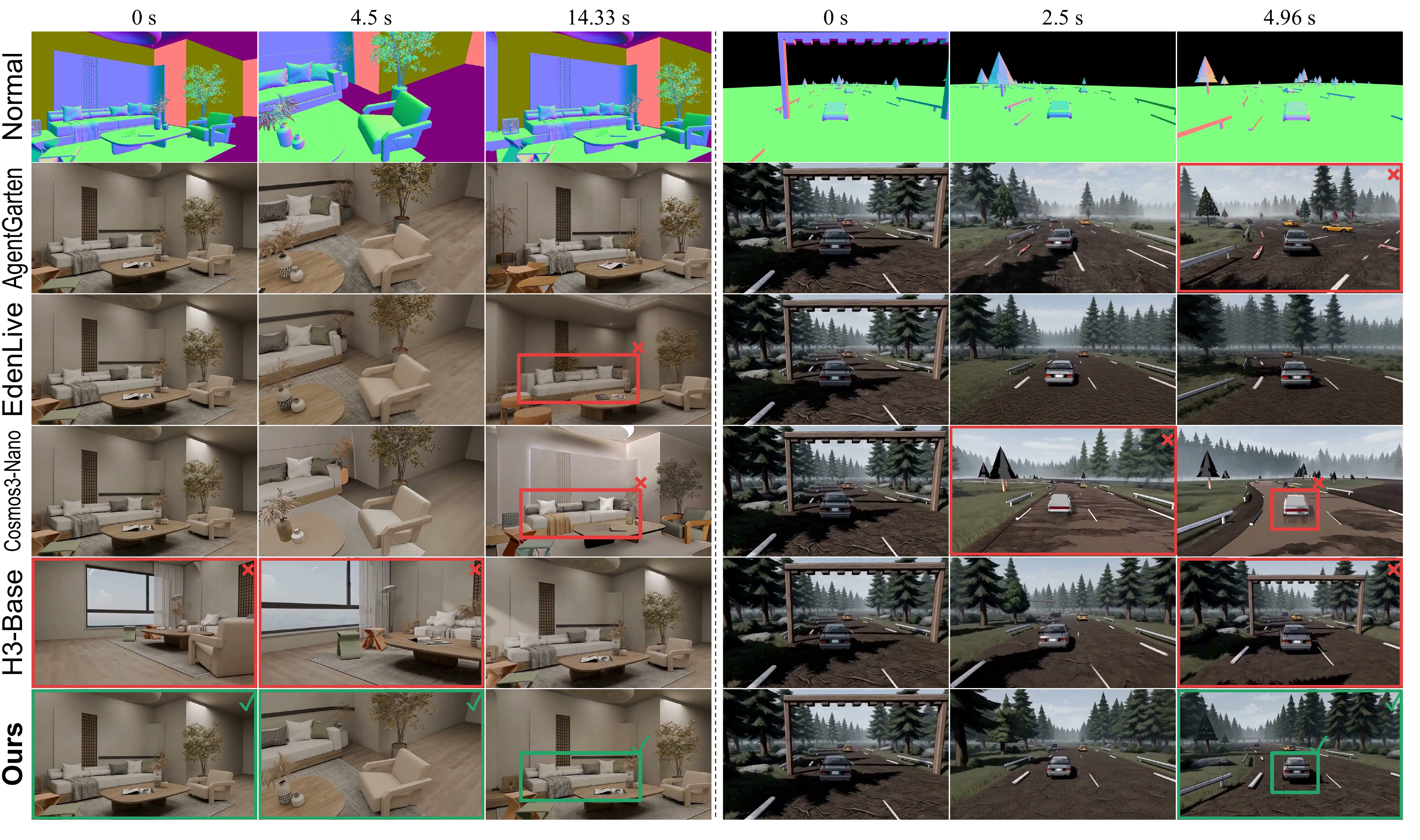}
    \caption{\textbf{Additional qualitative comparisons, cases 3--4.} Object Anchor preserves the sofa and cushions on revisit (left) and the car's appearance along the driving trajectory (right).}
    \label{fig:comparison_cases_3_4}
\end{figure}

Figures~\ref{fig:comparison_cases_1_2} and~\ref{fig:comparison_cases_3_4} extend Fig.~\ref{fig:exp_qualitative} with four cases of object motion, scene revisiting, and camera following.
The top rows show surface normals. Object Anchor takes surface normals and the first frame.
Baselines use their recommended settings and inputs. Models that require a first frame share it.

